\documentclass{article}

\usepackage{PRIMEarxiv}

\usepackage[utf8]{inputenc} 
\usepackage[T1]{fontenc}    
\usepackage{url}            
\usepackage{booktabs}       
\usepackage{amsfonts}       
\usepackage{nicefrac}       
\usepackage{microtype}      
\usepackage{lipsum}
\usepackage{fancyhdr}       
\usepackage{graphicx}       
\graphicspath{{media/}}     
\usepackage{amsmath}
\usepackage{graphicx}
\usepackage[colorlinks=true, allcolors=blue]{hyperref}
\usepackage{pdflscape}
\usepackage{caption}
\usepackage{subcaption}
\usepackage{tikz}
\usepackage{ifthen}
\usepackage{hyperref}       
\usepackage{pdflscape} 
\title{A New Definition of True Negatives in Multiclass Classification}
\author{Spencer Thomas\\
National Physical Laboratory\\
Hampton Road, Teddington, TW11 0LW\\
UK
}

\begin{document}

\maketitle

\begin{abstract}
In classification tasks, a true negative (TN) is defined as an instance correctly identified as not pertaining to the target class. This long standing definition is sufficient for binary cases, though when extending to multiclass problems, we argue the canonical definition is unreliable as it inflates performance scores based on TN. We demonstrate this with a range of classification models and datasets, showing in all our experiments that, while non-TN based metrics decrease with increasing number of classes, TN based performance metrics remain near constant. Our results indicate this is due to increasing proportion of TNs relative to the other components of the confusion matrix. The consequence being metrics reward instances correctly identified as not the target class, regardless of if they are correctly assigned or not. 
We present new definitions for true negatives in multiclass classification problems: TN$^\alpha$ the number of instances correctly not pertaining to the target class, but are themselves assigned to the correct target class; and TN$^\beta$ the number of instances correctly not pertaining to the target class, that are not assigned to the correct target class. This definition naturally extends from the binary case, and decouples true negatives in the multiclass case as TN = TN$^\alpha$ + TN$^\beta$. We propose the use of this new definition, TN$^\alpha$, in TN based metrics as more reliable performance indicators for classification models, demonstrating across a range of models and datasets. Finally, we highlight other potential issues in multiclass classification metrics due to the proportion of elements in the confusion matrix for true positives remaining fixed, where all other terms scale with the number of classes. Similarly to TN, this can lead to unreliable performance for increasing number of classes and highlighting possible opportunities for future definitions of performance metrics for multiclass classification.
\end{abstract}

\section{Introduction}

Classification is an important aspect of Artificial Intelligence and machine learning (ML) with ubiquitous applications across sectors. In binary problems the output of a classification model is either the positive class or the negative class, each of which can be correct or incorrect. Although multiple definitions exist (which are discussed later), it is simple to categorise these outputs in to four groups: true positives and true negatives (correct outputs), and false positives and false negatives (incorrect outputs). When we extend to more than two classes, we retain the definitions of true positives, correctly identified as the positive class, and incorrect outputs, incorrectly including a non-target class instance or excluding a target class instance. However, the definition of a true negative now becomes every instance that it does not belong to the target class and is not predicted to the target class \cite{sokolova_systematic_2009}. For multiclass problems, this definition is ill defined as this includes correctly identified samples not part of the target class regardless of whether or not they are correctly assigned. 
This is a fundamental issue for multiclass classification problems as the definition of a true negative is a foundational element for classification evaluation strategies, i.e. the confusion matrix and metrics derived from it. 

Despite decades of research in classification and metrics, and many real world applications forming multiclass problems, there has been little focus on the definitions of components of the confusion matrix for multiclass problems. Here we argue the one-vs-rest definition for true negatives in multiclass problems is effectively an imbalanced binary classification problem. Class imbalance is known to hinder classification models \cite{tharwat_classification_2020, branco_relevance-based_2017} impacting metrics such as Accuracy \cite{grandini_metrics_2020,mortaz_imbalance_2020},  Sensitivity, Precision and Specificity \cite{szabo_classification_2024}, and Receiver Operator Characteristic (ROC) curves (and metrics derived from them) \cite{he_learning_2009, davis_relationship_2006,saito_precision-recall_2015}. 
 
Multiple classes also yield multiple ways to report performance metrics of the model, typically these are instance-wise by computing a single value across all classes (micro averaging), or class-wise by computing the metric for each class and then taking the mean of these values (macro averaging) \cite{takahashi_confidence_2022, ma_loss_2021}. Other work has used the standard deviation across class-wise metrics values in a macro averaging approach as an indication of the uncertainty in the metric \cite{thomas_enhancing_2017}. Both, instance-wise and class-wise approaches are impacted by the definition of true negatives, as both use the one-vs-rest definition and therefore resemble an imbalanced binary problem. 

Multiple metrics are typically recommended to provide a more holistic view of model evaluation \cite{miller_review_2024, thomas_combining_2021, mccrory_cluster_2025}, though these need to be appropriate for the given task \cite{maier-hein_metrics_2024, reinke_understanding_2024}. There are also wider issues of \emph{exaggerated} interpretation of values \cite{miller_review_2024}, concerns about the suitability and robustness of benchmark rankings as indicators of model performance \cite{maier-hein_why_2018}, and possible redundancy in some groups of metrics \cite{farhadpour_selecting_2024}. For classification problems, all of these factors are built on the foundations of the confusion matrix and the definition of the terms within it. The implications of the ill-defined true negative in multiclass problems has significant potential, and to the best of our knowledge has not been addressed previously. 

Despite the ubiquitous application and enormous potential of deep learning, for classification problems these models will suffer the same consequences as traditional machine learning. This is because deep learning models for classification  (including language models) essentially produce feature vectors that are passed to a classification layer typically resembling a traditional machine learning model such as a sigmoid-based, distance-based, similarity-based, or metric-based model. Therefore the consequences for metric performance also extends to model training if using a loss function that is dependent on true negatives such as geometric means (of class-wise accuracy) based loss \cite{du_post-boosting_2017,ri_g-mean_2020}, Matthews Correlation Coefficient based loss \cite{abhishek_matthews_2021}, kappa based loss \cite{de_la_torre_weighted_2018} and sensitivity based losses \cite{bhat_aucreshaping_2023}. Furthermore, this also extends to measures such as Youden's index which can be used to select the optimal operating point of a model from a ROC curve \cite{xu_model-free_2014, ruopp_youden_2008}. 

In this paper we challenge the long standing definition of true negatives for multiclass problems. We propose two new definitions which disentangle the \emph{traditional} definition of true negatives for multiclass problems into a more felicitous extension of the binary definition and \emph{residual} term, which sum to the \emph{traditional} definition. Additionally, we demonstrate the implications of these definitions for a wide range of problems, with several classification models evaluated with a range of ubiquitous metrics.

\subsection{Definitions and Consequences}
Given a set of input samples $X$ and corresponding class labels $Y$, an arbitrary classification model $f$ is trained to learn a mapping  $f: X \rightarrow {Y}$ to maximise the agreement between the labels predicted by the model $f(X)=\hat{Y}$, and the true class labels $Y$. The concordance between $\hat{Y}$ and $Y$ can be used to construct a confusion matrix $A$ with elements $a_{ij}$. The rows of $A$ correspond to the elements in $Y$ (the correct labels) and the columns to the corresponding $f(X)$ outputs (the predictions). For a binary classification problem $A$ is a 2$\times$2 matrix with the straight forward definition of 
\begin{equation}
   A = \begin{bmatrix}
    a_{11} & a_{12} \\
    a_{21} & a_{22}
  \end{bmatrix} =     \begin{bmatrix}
    \text{TP} & \text{FN} \\
    \text{FP} & \text{TN}
    \end{bmatrix}~,
\end{equation}
where TP are true positives (instances of the target class correctly predicted as the target class), TN are true negatives (instances of non-target classes correctly predicted as non-target classes), FP are false positives (instances of non-target classes incorrectly predicted as the target class), and FN are false negatives (instances of the target class incorrectly predicted as non-target classes). 
However, when the number of class is greater than two these definitions conceptually stay the same, but must be adapted mathematically as we no longer have exchangeability with a positive and negative class. Instead we have increased the number of potential predictions while maintaining a single target class and we must generalise these definitions for larger confusion matrices $A$ for $C$ classes
\begin{equation}
   A = \begin{bmatrix}
    a_{11} & a_{12} & \cdots & a_{1C} \\
    a_{21} & a_{22} & \cdots & a_{2C} \\
    \cdots & \cdots & \cdots & \cdots \\
    a_{C1} & a_{C2} & \cdots & a_{CC} \\
  \end{bmatrix}~.
\end{equation}
Unlike the binary case, multiclass cases yield to class-wise values for TP, TN, FP and FN for $C>2$. The issue arises from the symmetry breaking of the binary case, where the TN are, implicitly not the target class but are also assigned to the correct class. Simply put, if you swap the positive and negative class in a binary problem, the TP and TN values also swap, referred to as exchange invariance \cite{sokolova_systematic_2009}, this is not the case for multiclass problems due to the definition of TN as we outline below.

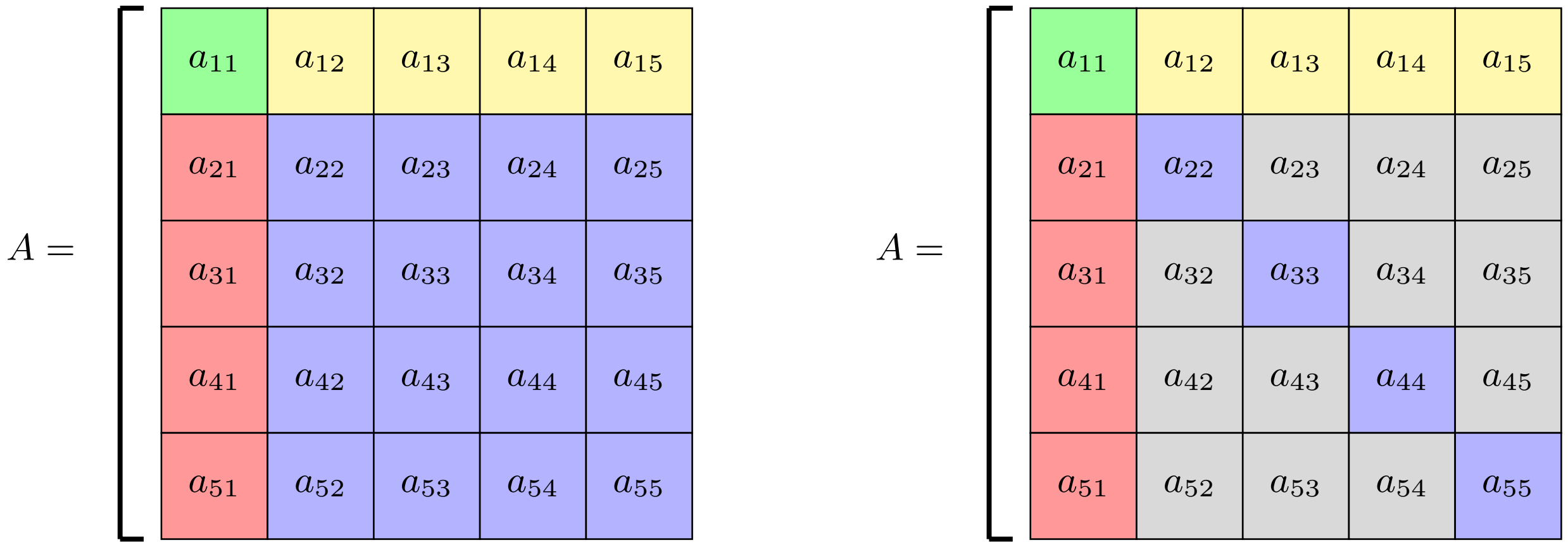
\begin{figure}
\centering
    \begin{subfigure}[b]{0.45\textwidth}
        \centering
        \resizebox{\linewidth}{!}{

\begin{tikzpicture}[font=\small]

\newcommand{\N}{5}          
\newcommand{\cell}{0.9}     

\foreach \i in {1,...,\N} {
  \foreach \j in {1,...,\N} {

    \def\fillcolor{blue!30}

    \ifthenelse{\i=1}{
      \ifthenelse{\j=1}{
        \def\fillcolor{green!40}
      }{
        \def\fillcolor{yellow!40}
      }
    }
    \ifthenelse{\j=1}{
        \def\fillcolor{red!40}
      }{
    }

    \pgfmathsetmacro{\xL}{(\j-1)*\cell}
    \pgfmathsetmacro{\yT}{(\N-\i)*\cell}
    \fill[\fillcolor] (\xL,\yT) rectangle ++(\cell,-\cell);
    \draw[black] (\xL,\yT) rectangle ++(\cell,-\cell);

    \node at (\xL+0.5*\cell,\yT-0.5*\cell) {$a_{\i\j}$};
  }
}

\draw[line width=1.2pt]
  (-0.35,-\cell) -- (-0.35,\N*\cell-\cell)
  (-0.35,\N*\cell-\cell) -- (-0.15,\N*\cell-\cell)
  (-0.35,-\cell) -- (-0.15,-\cell);
\node[left] at (-0.55,0.35*\N*\cell) {$A=\,$};

\end{tikzpicture}
}
        \caption{}
        \label{fig:confMatOld}
    \end{subfigure}
    \hfill
    \begin{subfigure}[b]{0.45\textwidth}
        \centering
        \resizebox{\linewidth}{!}{

\begin{tikzpicture}[font=\small]

\newcommand{\N}{5}          
\newcommand{\cell}{0.9}     

\foreach \i in {1,...,\N} {
  \foreach \j in {1,...,\N} {

    \def\fillcolor{gray!30}

    \ifthenelse{\j=\i}{
            \def\fillcolor{blue!30}
    }{
    }
    \ifthenelse{\i=1}{
      \ifthenelse{\j=1}{
        \def\fillcolor{green!40}
      }{
        \def\fillcolor{yellow!40}
      }
    }
    \ifthenelse{\j=1}{
        \def\fillcolor{red!40}
      }{
    }

    \pgfmathsetmacro{\xL}{(\j-1)*\cell}
    \pgfmathsetmacro{\yT}{(\N-\i)*\cell}
    \fill[\fillcolor] (\xL,\yT) rectangle ++(\cell,-\cell);
    \draw[black] (\xL,\yT) rectangle ++(\cell,-\cell);

    \node at (\xL+0.5*\cell,\yT-0.5*\cell) {$a_{\i\j}$};
  }
}

\draw[line width=1.2pt]
  (-0.35,-\cell) -- (-0.35,\N*\cell-\cell)
  (-0.35,\N*\cell-\cell) -- (-0.15,\N*\cell-\cell)
  (-0.35,-\cell) -- (-0.15,-\cell);
\node[left] at (-0.55,0.35*\N*\cell) {$A=\,$};

\end{tikzpicture}
}
        \caption{}
        \label{fig:confMatNew}
    \end{subfigure}
    \caption{A multiclass problem $C=5$ using class 1 as an example. (a) Traditional definitions: contribution of the elements from the confusion matrix $A$ to the TP (green, $a_{11}$), FP (yellow, top row excluding $a_{11}$), FN (red, first column excluding $a_{11}$), and TN (blue, remaining elements) when extending the binary definition to multiple classes. (b) New definition: from Eq.~(\ref{eq:TN_alpha}) TN elements now reduce to TN$^\alpha$ (blue) and yield a new group we refer to as TN$^\beta$ (grey), with the other terms retaining their definition.}
        \label{fig:confMat}
\end{figure}

The number of TP is consistent with the binary definition, as the target class is independent of the number of possible classes. We can compute the TP as the diagonal elements of the $A$ for the target classes. For the $i$th target class this is
\begin{equation}
    \text{TP}_i = a_{ii} ~.
\end{equation}
The FP, the incorrect prediction for the target class is the row sum (i.e. all the model predictions for instances for given target class) minus TP, corresponding element on the diagonal  
\begin{equation}
    \text{FP}_i = \sum_j^C a_{ij}-a_{ii}~.
\end{equation}
Similarly, the number of FN can be defined as the column sum of $A$ (i.e. all the instances from the target class, regardless of prediction) minus the diagonal elements (the TP), 
\begin{equation}
    \text{FN}_i = \sum_j^C a_{ji}-a_{ii}~.
\end{equation}
The number of TN, however is less straight forward, but can be defined as the elements that are not TP, FP or FN, from the total number of elements $N = \sum a_{ij}$,
\begin{equation}
    \label{eq:TN}
\begin{split}
    \text{TN}_i &= \text{N} - \text{TP}_i - \text{FP}_i - \text{FN}_i \\
    &= \sum_{ij} a_{ij} - \sum_j a_{ij} - \sum_j a_{ji} + a_{ii}\\
    &= \sum_{\substack{j \neq i \\ k \neq i}} a_{jk}~.
\end{split}
\end{equation}
It is this definition, consistent with \cite{rainio_evaluation_2024, zeng_invariance_2025}, that in this work we will demonstrate is problematic as it scales with $C$ and as a consequence metrics that use TN may be misleading for multiclass problems. As illustrated in Fig.~\ref{fig:confMatOld} models are effectively rewarded for any assignment providing it is not the target class irrespective of the prediction itself. More specifically, for an increasing number of classes, TP$_i$ remains constant but TN$_i$ scales with $(C-1)^2$, meaning TN$_i$ are inflated as more classes are added to a problem regardless of a models ability to correctly assign them. This means that the TN elements effectively become the negative class in a binary problem due to the one-vs-rest approach and the problem becomes increasingly imbalanced.
A critical consequence is that a \emph{model} can remain fixed, yet its performance can improve simply by adding more TN cases regardless of them being assigned incorrectly.



\subsection{New Definitions}
Therefore we propose a new quantity, TN$^\alpha$, that naturally extends the definition of TN in binary problems. The definition considers assignments that are both correctly not the target class {\bf and} have been assigned correctly to their respective class. Formally, we define TN$^\alpha$ as the trace of the confusion matrix minus the TP for the target class, 
\begin{equation}
    \label{eq:TN_alpha}
\begin{split}
   \text{TN}_i^\alpha &= \sum_{\substack{j}} a_{ij} - a_{ii}\\
    &= \sum_{\substack{j \neq i}} a_{ij} ~.
\end{split}
\end{equation}
As can be seen in Fig.~\ref{fig:confMatNew} (blue squares), this provides a more felicitous extension of the binary definition, compared to the \emph{traditional} definition in Fig.~\ref{fig:confMatOld}, by restricting the definition to the diagonal elements of the confusion matrix (i.e. the correctly assigned instances). This maintains the exchangeability between TP and TN in the multiclass case that is present in the binary case. Additionally, this make the definition of TN$^\alpha$ more comparable with the FN and FP definitions in the multiclass case (see Fig.~\ref{fig:confMatNew}).  
It follows that we can also define the samples correctly excluded from the target class, but are incorrectly assigned to their corresponding class, TN$^\beta$, using Eq.~(\ref{eq:TN}) and Eq.~(\ref{eq:TN_alpha}),
\begin{equation}
\begin{split}
     \text{TN}_i^\beta &= \text{TN}_i - \text{TN}_i^\alpha~ \\
     & = \sum_{\substack{j \neq i \\ k \neq i}} a_{jk} - \sum_{\substack{j \neq i}} a_{ij}  \\
    &= \sum_{\substack{j \neq i \\ k \neq i \\ k \neq j}} a_{jk} ~.
\end{split}
\end{equation}


Performance metrics such as Accuracy, Specificity etc can be calculated with TN$^\alpha$ in place of TN to account for fewer correct assignments. It is worth noting that as this relates to the definition of the true negatives in the confusion matrix, underpinning the calculation of many performance metrics for the model, regardless if the \emph{micro} or \emph{macro} averaging strategies are used.

\section{Methods}

\subsection{Experiments}
\label{sec:exp}
We consider several types of classification models and datasets to demonstrate the universal nature of the consequences of the definition of TN for multiclass problems. Specifically we consider a softmax function (trained using cross entropy loss for 2000 Epochs) due to its ubiquitous uses as a classification layer in deep learning models, and commonly used ML classification models, K nearest neighbours (KNN) with $k=1$ and using Euclidean Distance, a support vector machine (SVM) with a linear kernel, and a Decision Tree. All experiments are performed in MATLAB version '25.2.0.3150157 (R2025b) Update 4' using the default parameters for models unless otherwise stated. We assume that ensembles based methods, such as random forest, would exhibit this behaviour either at the individual model level or at the ensemble level depending on the voting strategy employed. 

We note that the purpose of this work is not to achieve state of the art performance results, but to demonstrate the impact of the ill-defined TN. As such we employ a deep learning model as a feature extractor for our data (see Section~\ref{sec:data}) which are then parsed to the auxiliary classification models. For comparability to a wide range of literature for classification tasks, we use a ResNet50 model initialised with weights pretrained on ImageNet for all data unless specified otherwise. Feature vectors are extracted from the ResNet50 model at the Global Average Pooling layer just before the classification layer in the model pretrained on ImageNet. The extracted features are passed to the classification models for our experiments using the default training and testing splits provided by the datasets. As we are training and evaluating classification models only, we do not use the validation subset if present. 

\subsection{Data}
\label{sec:data}
We consider several imaging datasets to demonstrate the independence of domain or modality for the impact of true negatives on classification performance in multiclass problems. We include typical computer vision benchmark problems MNIST \cite{MNIST} and CIFAR-10 \cite{Krizhevsky2009}, as well as medical imaging datasets MedMNIST \cite{medmnistv1,medmnistv2}; BloodMNIST \cite{acevedo_dataset_2020}, DermaMNIST \cite{tschandl_ham10000_2018}, OrganMNIST (sagittal) referred to here as OrganSMNIST \cite{bilic_liver_2023, xu_efficient_2019}, PathMNIST \cite{PathMNIST}. All image datasets use a ResNet50 feature extractor prior to classification, except for MNIST where images are flattened to a 1D vector which is used as input to the auxiliary classifiers directly. This is primarily due to the simplicity of the MNIST dataset but also to provide evidence that our observations are not due to the ResNet50 feature extractor. 
These datasets differ in the number of classes $C$, modality of images, number of instances and underlying task complexity and are summarised in Table~\ref{tab:data}.

\begin{table}[h]
    \centering
    \caption{Summary of the datasets used in this work}
    \begin{tabular}{c|c|c|c}
         Dataset & Image Type & Classes & Images  \\
         \hline
         MNIST & Benchmark & 10 & 60k  \\
         CIFAR-10 & Benchmark & 10 & 60k  \\
         BloodMNIST & Microscopy & 8 & 17k\\ 
         PathMNIST & Pathology & 9 & 107k \\ 
         DermaMNIST & Photograph & 7 &  10k  \\
         OrganSMNIST & CT & 11 &  25k  \\
    \end{tabular}
    \label{tab:data}
\end{table}

\subsection{Metrics}
\label{sec:metrics}
There are a large number of metrics for evaluating classification problems, of interest to this work is the differentiation between metrics that involved TN and those that do not. We consider several metrics, with a particular focus on accuracy and sensitivity due to the impact of TN. Commonly used \emph{base} metrics for $N$ instances are derived directly from the confusion matrix  

\[
\text{Accuracy} = \frac{TP + TN}{N}~,
\]

\[
\text{Precision} = \frac{TP}{TP + FP}~,
\]

\[
\text{Sensitivity} = \frac{TP}{TP + FN} = \text{Recall}~,
\]

\[
\text{Specificity} = \frac{TN}{TN + FP}~,
\]

\[
\text{Negative Predictive Value (NPV)} = \frac{TN}{TN + FN}~.
\]

More \emph{complex} metrics can be derived from these values \cite{zeng_invariance_2025} and hence are omitted from our analysis for brevity. We note the following commonly used metrics intentionally excluded here as they are derived from the \emph{base} metrics above, 
\begin{equation}
\nonumber
\begin{array}{cc}
    \text{F1} = \frac{2(\text{Precision} \cdot \text{Sensitivity})}{(\text{Precision} + \text{Sensitivity})} ~, \\ ~ \\ 
    \text{Informedness (Youden's Index)} = \text{Sensitivity + Specificity} - 1 ~, \\  ~ \\ 
    \text{Markedness} = \text{Precision + NPV} - 1 ~, \\  ~ \\ 
    \text{Matthews Correlation Coefficient} = \sqrt{\text{Informedness} \cdot \text{Markedness}} ~.
\end{array}
\end{equation} 

A notable additional metric included in our analysis is Net Benefit as it is often used as a decision making metric as it balances the benefit of taking a decision with the potential harm it may cause. The definition of Net Benefit is
\[
\text{Net Benefit} =  \frac{TP}{N} - \frac{p_t}{1-p_t} \frac{FP}{N} \]
this differs from the other metrics as the dependence on TN is at most indirectly though $N$. It also requires a definition of a threshold $p_t$, that will be specific to the subtask in the evaluation. For simplicity, we consider three values for $p_t$; high (0.7), balanced (0.5) and low (0.1) values. 

We do not consider Area Under the Receiver Operating Characteristic (AUC) based metrics in this work for three related reasons. First, the metrics considered in this study evaluate classifier performance at a fixed operating point, whereas the AUC summarises performance across all possible decision thresholds. Consequently, the AUC characterises a fundamentally different aspect of classifier behaviour and is not directly comparable to the fixed-threshold metrics considered here. Second, by aggregating performance over all thresholds, the AUC may obscure behaviour at the specific operating point relevant to a particular application, including performance characteristics that are important in practice. Finally, AUC has been criticised as an incoherent performance measure because comparisons between classifiers implicitly depend on different underlying misclassification cost distributions, meaning that different decision rules may effectively be evaluated under different criteria \cite{hand_measuring_2009}.

\subsection{Evaluation}
\label{sec:evals}
Our experiments consist of evaluating the performance of classification models for multiclass problems for an increasing number of classes. For a multiclass problem with $C$ classes we extract subsets with an increasing number of classes ranging $c_i$ = 2$\dots C$, i.e. ranging from a binary subset of the problem to the full $C$ classes. 
The subset of classes is obtained by randomly selecting (without replacement) $c_i$ classes from $C$ available. From these subsets we compute evaluation metrics class-wise (Macro averaging) for each classification model and dataset at every $c_i$ value from $c_i$ = 2$\dots C$. We repeat the selection of each subset independently 10 times at each $c_i$ to account for variation in class size and complexity. The results are reported as the median values with the median absolute deviation over the 10 independent repeats. We note the following limitations in this approach, 1) we independently select the classes in each subset, but these subsets are not independent as they contain overlapping classes, 2) at $c_i = C$ all classes and subsets only differ by class ordering, 3) for large $c_i$ relative to $C$ the diversity in the subsets is low and not a reflection of improved precision due to point 1). 

When selecting the subsets, we guarantee the same classes are selected in both the training and testing sets by retaining the randomised class indices to ensure the model is being evaluated on data it has seen in training. We use the default training and testing splits in the original datasets to ensure no data leakage. For $c_i = C$ each \emph{random} subset contains the same classes by definition, with a shuffled order, and any differences in the results are due to slight variations in the 10 independent classifiers trained. This manifests as small ranges of median absolute deviations across the 10 runs when $c_i = C$.

\section{Results and Discussion}

\begin{landscape}
\begin{figure}[!]
     \centering
     \resizebox{\linewidth}{!}{%
    \begin{minipage}{\linewidth}
     \centering
     \begin{subfigure}[b]{0.15\textwidth}
         \centering
         \includegraphics[width=\textwidth]{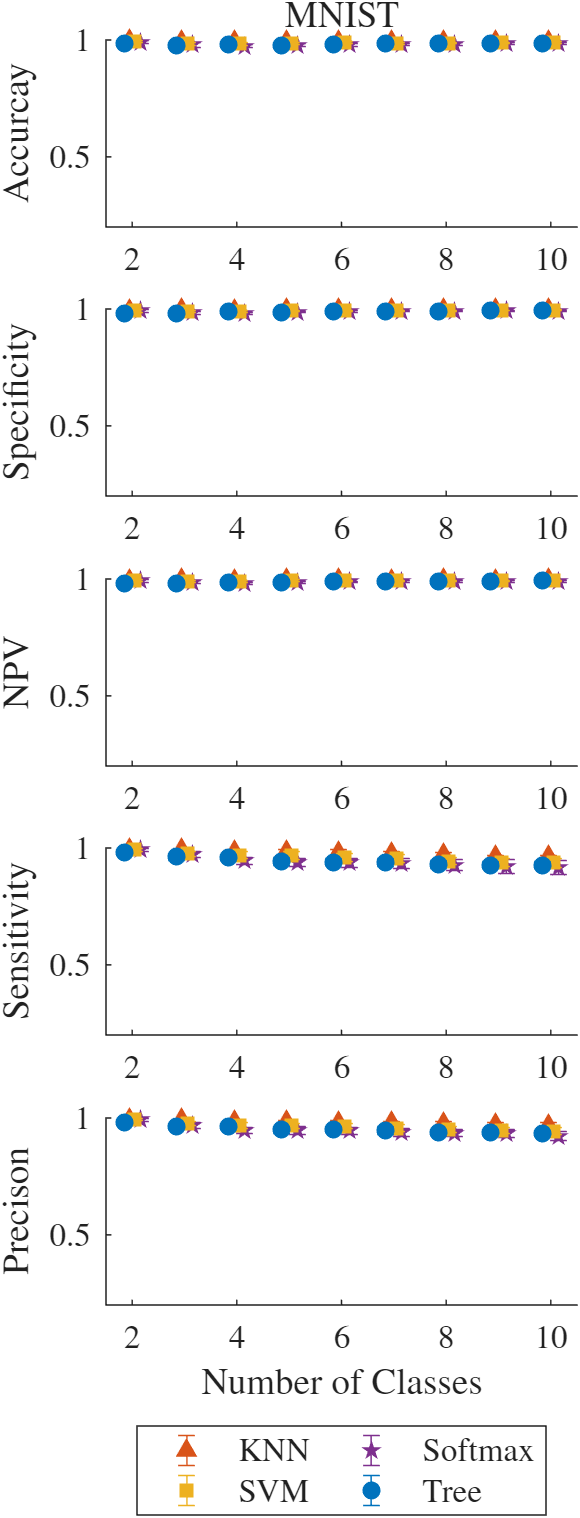}
         \caption{}
         \label{fig:MNIST}
     \end{subfigure}
     \hfill      
     \begin{subfigure}[b]{0.15\textwidth}
         \centering
         \includegraphics[width=\textwidth]{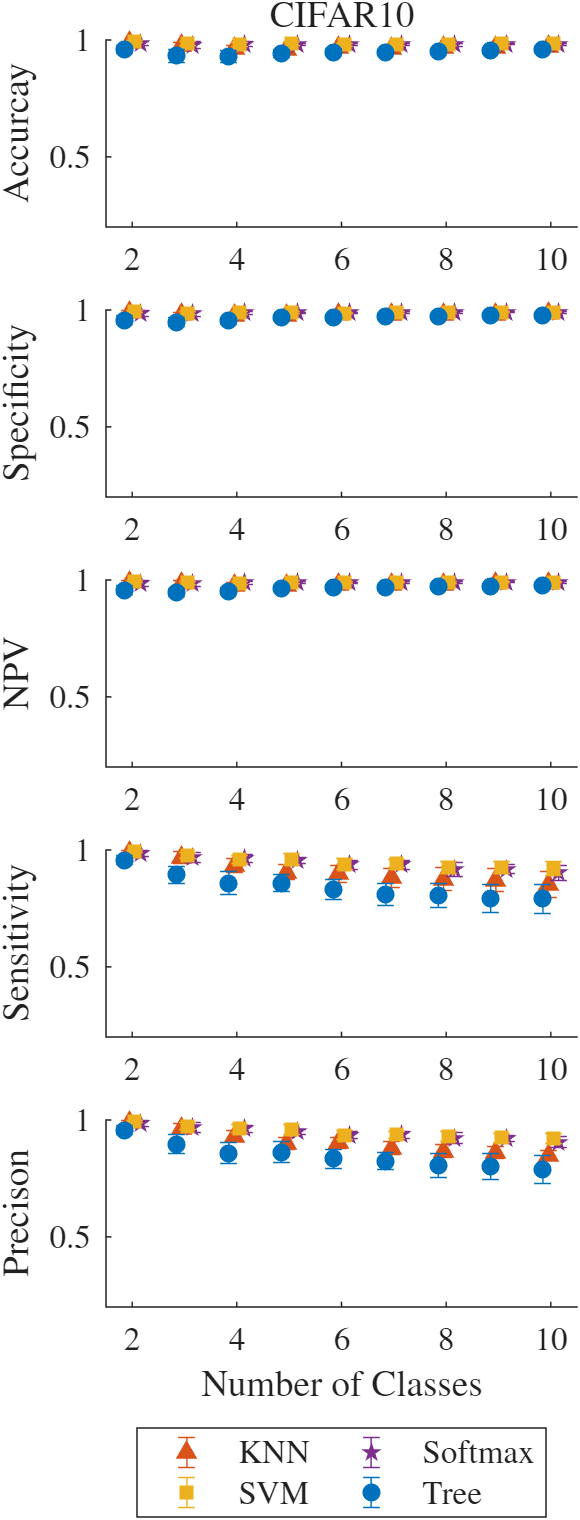}
         \caption{}
         \label{fig:CIFAR10}
     \end{subfigure}
     \hfill    
     \begin{subfigure}[b]{0.15\textwidth}
         \centering
         \includegraphics[width=\textwidth]{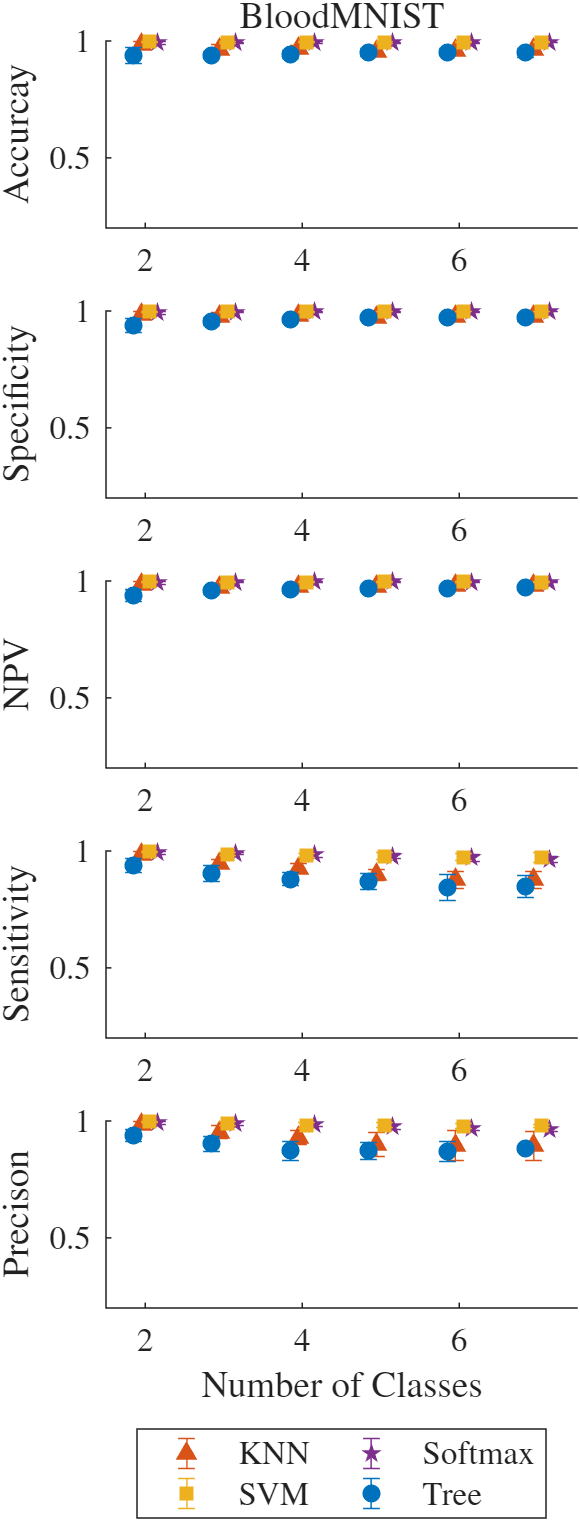}
         \caption{}
         \label{fig:BloodMNIST}
     \end{subfigure}
     \hfill
     \begin{subfigure}[b]{0.15\textwidth}
         \centering
         \includegraphics[width=\textwidth]{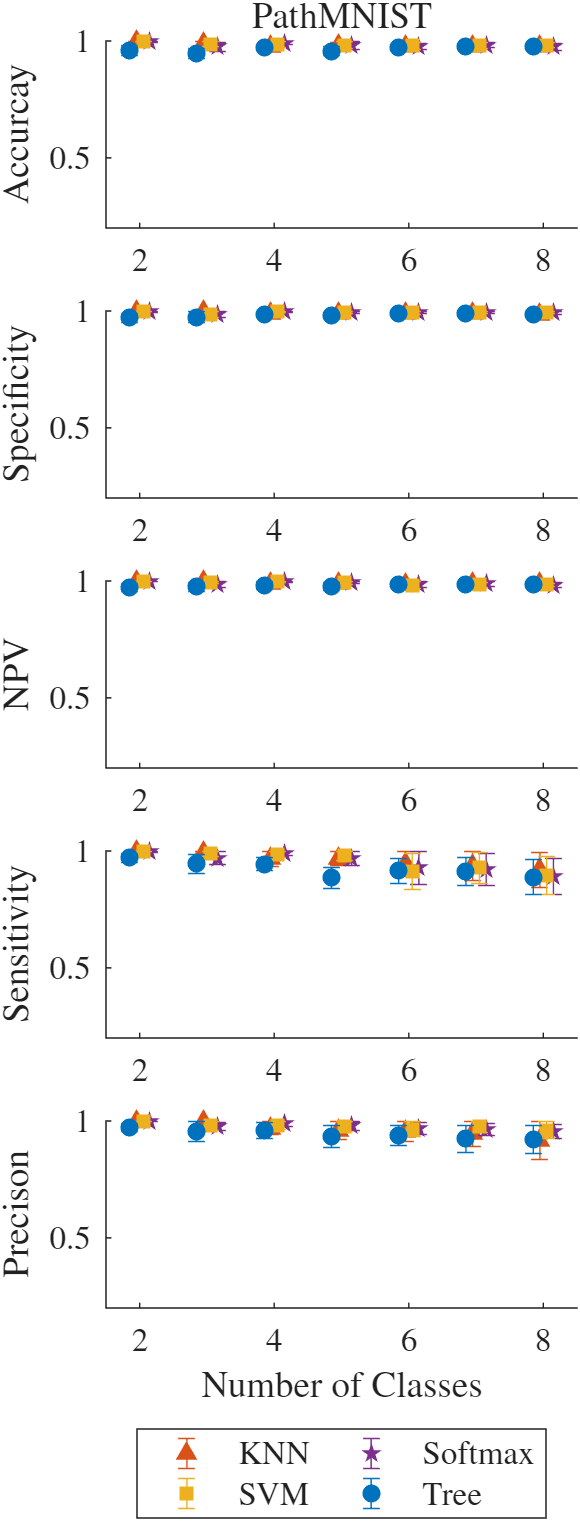}
         \caption{}
         \label{fig:PathMNIST}
     \end{subfigure}
     \hfill
     \begin{subfigure}[b]{0.15\textwidth}
         \centering
         \includegraphics[width=\textwidth]{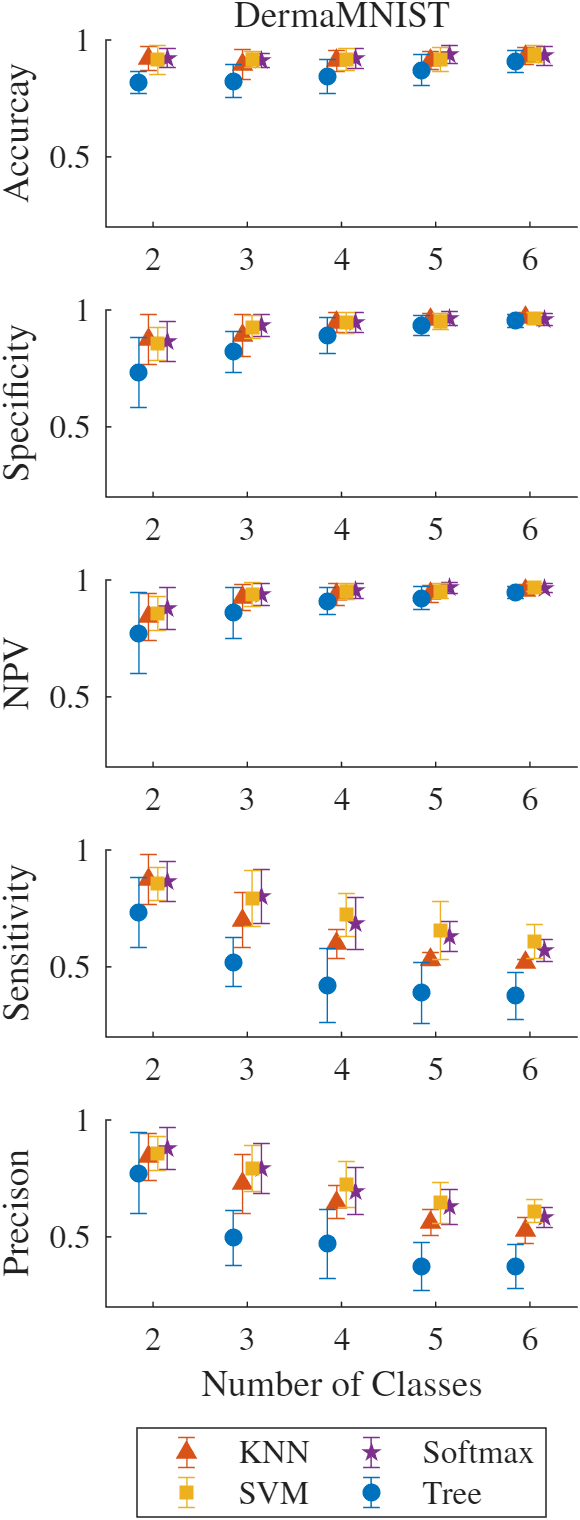}
         \caption{}
         \label{fig:DermaMNIST}
     \end{subfigure}
     \hfill
     \begin{subfigure}[b]{0.15\textwidth}
         \centering
         \includegraphics[width=\textwidth]{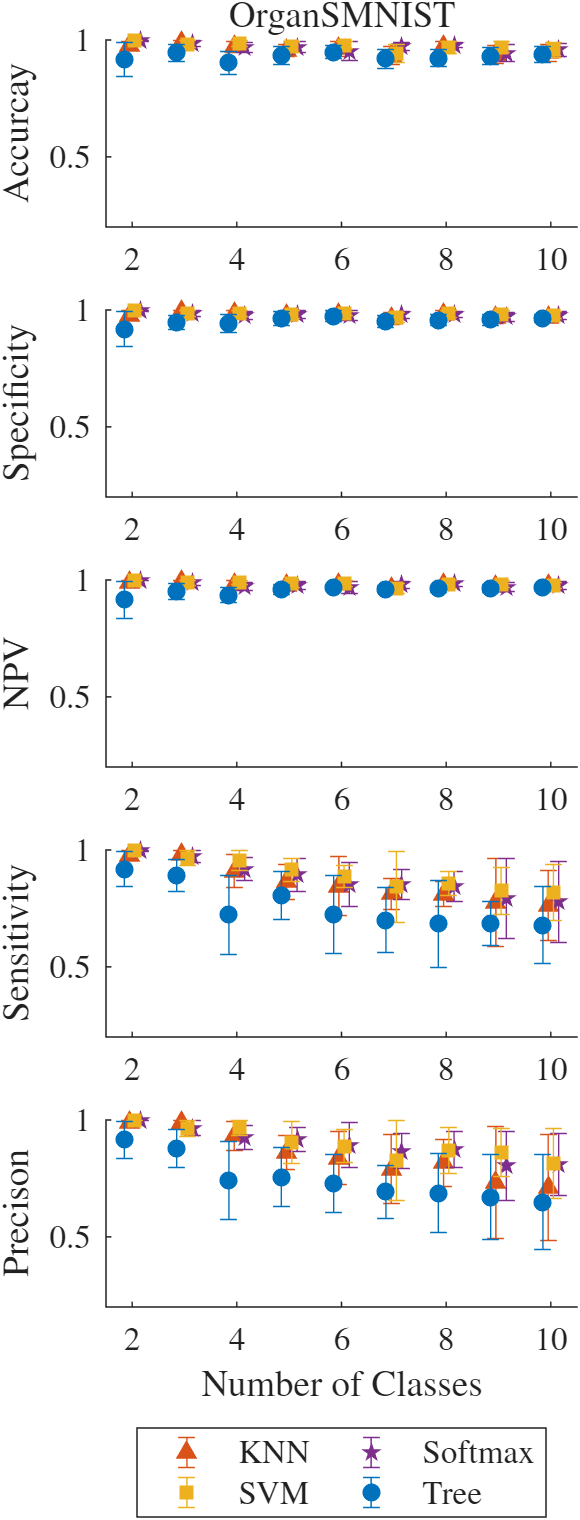}
         \caption{}
         \label{fig:OrganSMNIST}
     \end{subfigure}
     \hfill
        \end{minipage}
}
      \caption{Examples results from multiple datasets and performance metics. Points are median values and errorbars are median absolute deviation from the class-wise scores over 10 class subsampling runs.}
    \label{fig:results}  
\end{figure}
\end{landscape}

The consequence of the definitions of TN is clearly demonstrated in Fig.~\ref{fig:results}. For all datasets and models we observe that as the number of classes for a problem increase, the accuracy, specificity and NPV remains approximately constant or slightly increasing appearing to be insensitive to this increase. This is consistent across all datasets and models. Sensitivity and Precision, on the other hand, decreases comparatively rapidly as the number of classes increase, with Softmax and SVM classifiers appearing more robust than the KNN and decision trees based models (Fig.~\ref{fig:results} rows four and five respectively). We argue that these behaviours are driven by the presence of TN in the definition of Accuracy, Specificity and NPV, and the lack of TN in the definition of Sensitivity and Precision. These are driven by two distinct factors. Firstly, the insensitivity of Accuracy, Specificity and NPV with the number of classes is driven by the original definition of TN. This is due to the increasing number of components in the confusion matrix (see Fig.~\ref{fig:confMatNew}) that contribute to TN as the number of classes grow. This manifests as an increased proportion of TNs with number of classes Fig.~\ref{fig:Proportion} (upper curves, open points) that is consistent across all models and datasets. Secondly, the decreasing trends in Sensitivity and Precision in Fig.~\ref{fig:results} are driven by the fact that TP are from a single element in the confusion matrix, $a_{ii}$, regardless of the number of classes. This manifests as a decreasing proportion of confusion matrix elements to TP as the number of classes increases, Fig.~\ref{fig:Proportion} (lower curves, closed points).

The consequence of the increased TN contribution is that the model is rewarded for correctly excluding a sample from the target class, but not penalised if it is still incorrectly assigned to one of the other classes. This is compounded as the number of classes increases due to the increasing proportion of TN and decreasing the proportion of TP shown in Fig.~\ref{fig:Proportion}. As the number of classes increases, the multiclass problem approximates a binary problem with class imbalance, that is known to make some metrics misleading, and visualised by the number in Fig.~\ref{fig:confMat}. Inclusion of the `off diagonal' TNs, which we define as TN$^\beta$ (see grey boxes in Fig.~\ref{fig:confMatNew}), in the traditional definition of TNs leads to an over estimation of TN for all models and classifiers, Fig.~\ref{fig:TNOverEstimate}. This over estimation of TNs underpins the apparent \emph{robustness} of Accuracy, Specificity and NPV in Fig.~\ref{fig:results}. Where the \emph{robustness} of these metrics is driven by flawed definition of TN rather than model performance or metric characteristics. 

In our new definition, TN$^\alpha$, we obverse a near constant proportion of true negatives in general for $C>2$ (see Fig.~\ref{fig:ProportionAlpha}), compared to the increasing trend in Fig.~\ref{fig:Proportion}. For both BloodMNIST and PathMNIST, $C=3$ is slightly lower than the other multi-class cases but is still comparable when considering the error bars. For CIFAR-10 both $C=3$ and $C=4$ are lower but the $C\geq5$ exhibit constant proportions. MNIST is the only dataset not to show a constant proportion, though this is primarily due to the simplicity of this task meaning there are not many `off diagonal' values in the confusion matrix as seen in the relatively low TN overestimation in Fig.~\ref{fig:TNOverEstimate}.  

The newly defined TN$^\alpha$ can be used instead of the traditional TN in any metric $D$, such as those listed in Section~\ref{sec:metrics}, which we denote as $D^\alpha$. We repeat the experiments listed in Section~\ref{sec:exp} for compute Accuracy$^\alpha$ defined as
\[
\text{Accuracy}^\alpha = \frac{TP + TN^\alpha}{N}~,
\]
Note that Accuracy$^\alpha$, includes the total number of instances ($N$) in the denominator, with TN$^\alpha$ redefining the {\emph correctly predicted negatives}. The use of $N$ in both Accuracy and Accuracy$^\alpha$ is to capture the ratio of correct predictions and {\bf all instances}. The justification to exclude TN$^\beta$ elements (the TN `off diagonals') in performance assessments has been outlined throughout this work. However, we have no justification for why these should be excluded from the total number of instances in assessments, i.e. $N$ should remain fixed. The definition of TN$^\alpha$ in Accuracy$^\alpha$ leads to a general decline in performance with increasing number of classes (Fig.~\ref{fig:metric_TNalpha}). The trend for Accuracy$^\alpha$ more closely resembles that of Sensitivity and Precision, rather than (Accuracy) reaming constant in Fig.~\ref{fig:results}. All datasets and models exhibit this trend, though the difference between Accuracy and Accuracy$^\alpha$ for MNIST is marginal due to the simplicity of this problem and therefore few TNs compared to the other datasets. We also note that the smaller datasets, BloodMNIST, DermaMNIST and OrganSMNIST show a greater decrease in performance for increasing classes compare to the datasets with a larger number of instances. 

We also repeat the experiments for Specificity$^\alpha$ defined as 
\[
\text{Specificity}^\alpha = \frac{TN^\alpha}{TN^\alpha + FP}~.
\]
Note we use TN$^\alpha$ in both the numerator and denominator, as Specificity is a measure of correctly identified negatives, therefore differing from the Accuracy$^\alpha$ case. Here we see the same trends as in Fig.~\ref{fig:results} as Fig.~\ref{fig:metric_TNalpha}, due to the number of TN and TN$^\alpha$ being an order of magnitude larger than FP in our experiments. In other real-world cases, the number of TNs may not dominate FP and therefore TN$^\alpha$ should be used to compute Specificity$^\alpha$ to improve reliability and generality. 

Although not defined by the number of TNs, Net Benefit also exhibits a dependence with the number of classes (see Fig.~\ref{fig:Netbenefit}), which we conclude is due to the decreasing proportion of TP (filled points in Fig.~\ref{fig:Proportion}). Therefore the contributing elements of the confusion matrix to the calculation of TP are constant, i.e. it is only $a_{ii}$ regardless of the number of classes. However, the number of elements contributing to FP is $C-1$ for $C$ classes (yellow boxes in Fig.~\ref{fig:confMatNew}), as well as the increase in $N$ with more classes in our experiments, leading to a decrease of Net Benefit for increasing $C$.



\section{Conclusions}
In this work we have proposed a new definition of true negatives for multiclass classification problems. We provide theoretical justification for this new definition supplemented with experimental results demonstrating the impact using several classification models and datasets. 

Our results demonstrate that performance metrics dependent on the number of true negatives appear artificially robust to an increasing number of classes. We show this is due to the increasing proportion of true negative elements, rather than the model itself. Although the number of elements of the confusion matrix is independent of the size of each element, we observe this phenomenon in several datasets including real-world medical imaging data, and for several models. Our results indicate that true negative based metrics do not provide reliable performance assessments of AI model for multiclass classification problems and can be therefore misleading. 

For the proposed definition of true negatives, TN$^\alpha$, our results demonstrate that it is independent of the number of classes. Moreover, this new definition can be used with existing metrics to provide a more reliable estimate of model performance for multiclass problems. Our recommendations are to use the proposed new definition of true negative, TN$^\alpha$ in traditional performance metrics such Accuracy and Specificity for multiclass problems.

We additionally observe an impact on true positives as the contributing elements in the confusion matrix are fixed, thus its contribution decreases as the number of classes grows. We observe a decrease in Net Benefit for an increasing number of classes, which we hypothesise is due to the fixed contribution of true positives in the confusion matrix leading to a decreasing ratio of true positives to the total number of instances, with an increasing number of classes. This highlights other potential biases for multiclass classification evaluation metrics when the number of classes increases that should be the subject of future investigations. 

\section*{Acknowledgements}
 
This work was supported by the National Measurement System funded by the Department for Business Innovation, Science and Technology (BIST) 

\begin{landscape}
\begin{figure}[!]
     \centering
     \resizebox{\linewidth}{!}{%
    \begin{minipage}{\linewidth}

     \centering
     \begin{subfigure}[b]{0.15\textwidth}
         \centering
         \includegraphics[width=\textwidth]{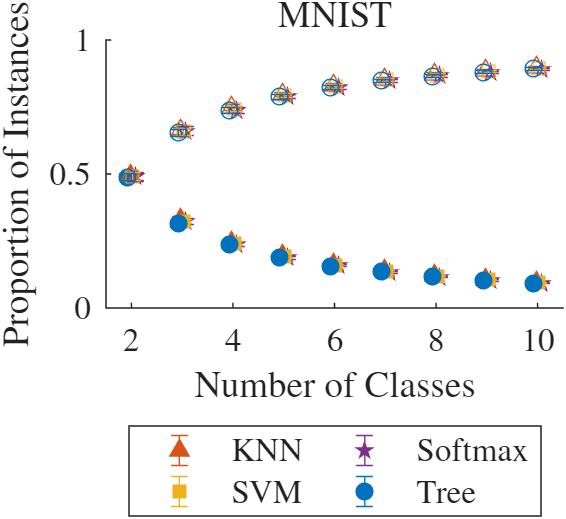}
         \caption{}
     \end{subfigure}
     \begin{subfigure}[b]{0.15\textwidth}
         \centering
         \includegraphics[width=\textwidth]{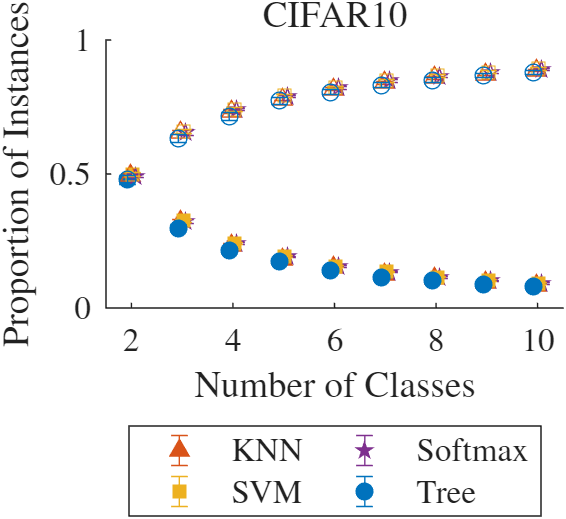}
         \caption{}
     \end{subfigure}
     \begin{subfigure}[b]{0.15\textwidth}
         \centering
         \includegraphics[width=\textwidth]{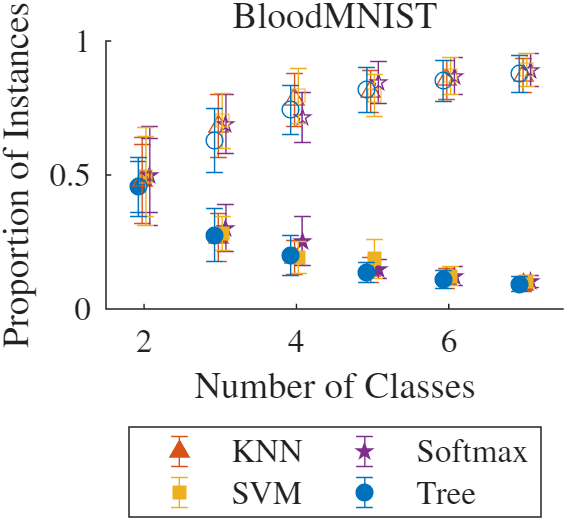}
         \caption{}
     \end{subfigure}
     \begin{subfigure}[b]{0.15\textwidth}
         \centering
         \includegraphics[width=\textwidth]{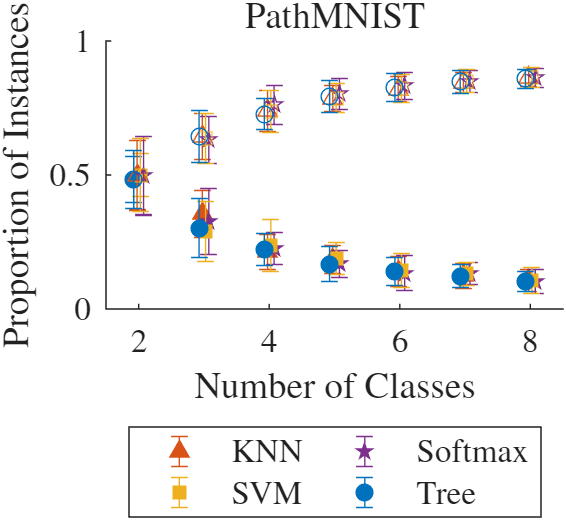}
         \caption{}
     \end{subfigure}
     \begin{subfigure}[b]{0.15\textwidth}
         \centering
         \includegraphics[width=\textwidth]{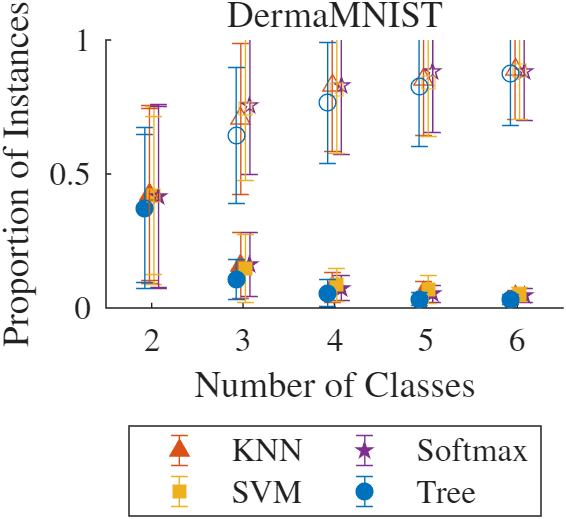}
         \caption{}
     \end{subfigure}
     \begin{subfigure}[b]{0.15\textwidth}
         \centering
         \includegraphics[width=\textwidth]{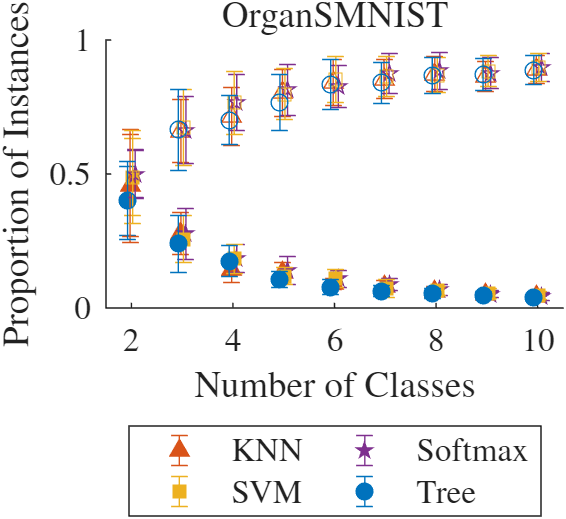}
         \caption{}
     \end{subfigure}
      \end{minipage}
}
    \caption{Proportion of TN$^\alpha$ elements (open points) and TP elements (filled points) within all instances in the confusion matrix for increasing number of classes. Points are median values and errorbars are median absolute deviation from the class-wise scores over 10 class subsampling runs.}
    \label{fig:Proportion} 
\end{figure}

\begin{figure}[!]
     \centering
     \resizebox{\linewidth}{!}{%
    \begin{minipage}{\linewidth}
    \centering
     \begin{subfigure}[b]{0.15\textwidth}
         \centering
         \includegraphics[width=\textwidth]{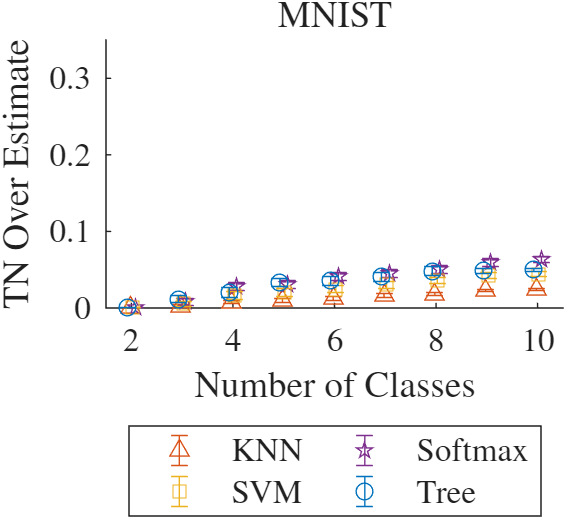}
         \caption{}
         \label{fig:MNIST_TNOverEstimate}
     \end{subfigure}
     \begin{subfigure}[b]{0.15\textwidth}
         \centering
         \includegraphics[width=\textwidth]{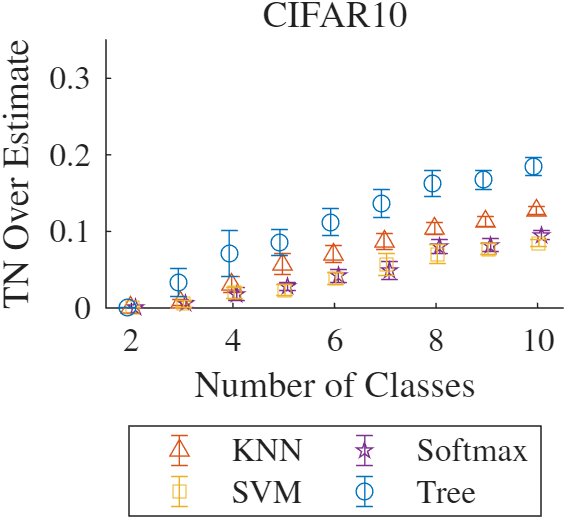}
         \caption{}
         \label{fig:CIFAR10_TNOverEstimate}
     \end{subfigure}
     \begin{subfigure}[b]{0.15\textwidth}
         \centering
         \includegraphics[width=\textwidth]{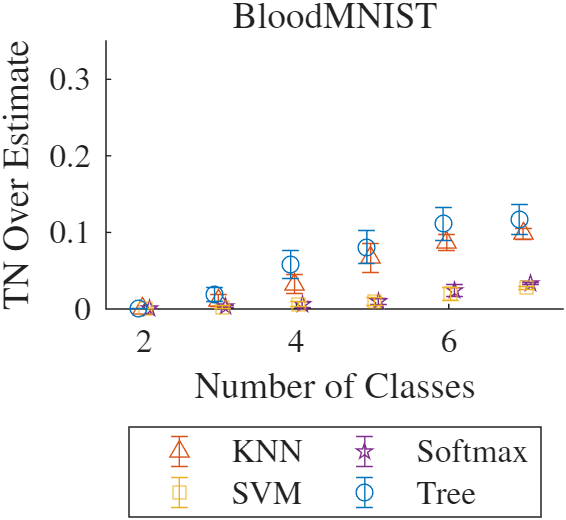}
         \caption{}
         \label{fig:BloodMNIST_TNOverEstimate}
     \end{subfigure}
     \begin{subfigure}[b]{0.15\textwidth}
         \centering
         \includegraphics[width=\textwidth]{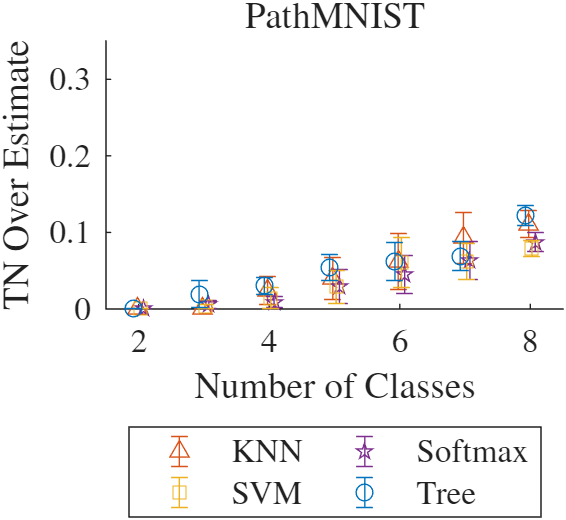}
         \caption{}
         \label{fig:PathMNIST_TNOverEstimate}
     \end{subfigure}
     \begin{subfigure}[b]{0.15\textwidth}
         \centering
         \includegraphics[width=\textwidth]{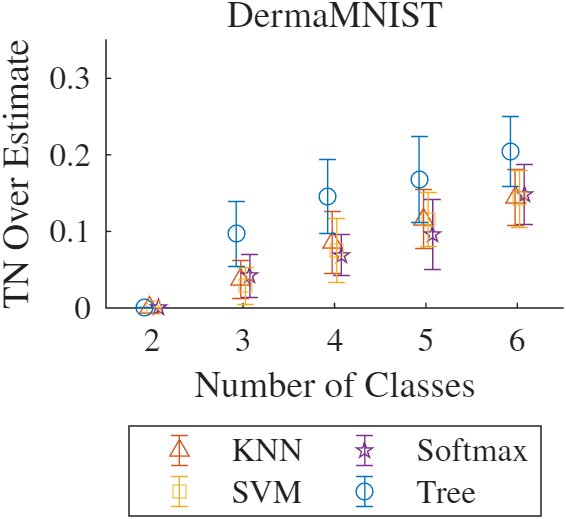}
         \caption{}
         \label{fig:DermaMNIST_TNOverEstimate}
     \end{subfigure}
     \begin{subfigure}[b]{0.15\textwidth}
         \centering
         \includegraphics[width=\textwidth]{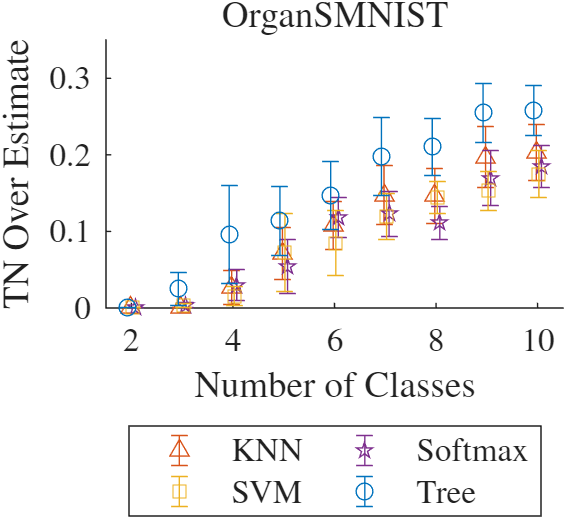}
         \caption{}
         \label{fig:OrganSMNIST_TNOverEstimate}
     \end{subfigure}
         \end{minipage}
}
      \caption{TN over estimate as a fraction of all samples, TN$^\beta$ / N. Points are median values and errorbars are median absolute deviation from the class-wise scores over 10 class subsampling runs.}
    \label{fig:TNOverEstimate}  
\end{figure}

\begin{figure}[!]
     \centering
     \resizebox{\linewidth}{!}{%
    \begin{minipage}{\linewidth}
    \centering
     \begin{subfigure}[b]{0.15\textwidth}
         \centering
         \includegraphics[width=\textwidth]{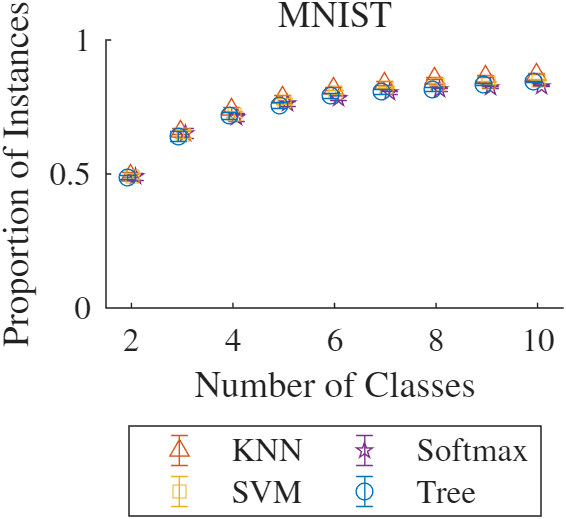}
         \caption{}
     \end{subfigure}
     \begin{subfigure}[b]{0.15\textwidth}
         \centering
         \includegraphics[width=\textwidth]{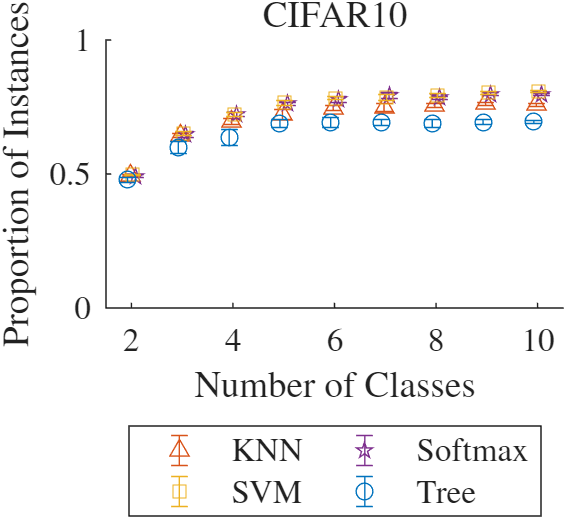}
         \caption{}
     \end{subfigure}
     \begin{subfigure}[b]{0.15\textwidth}
         \centering
         \includegraphics[width=\textwidth]{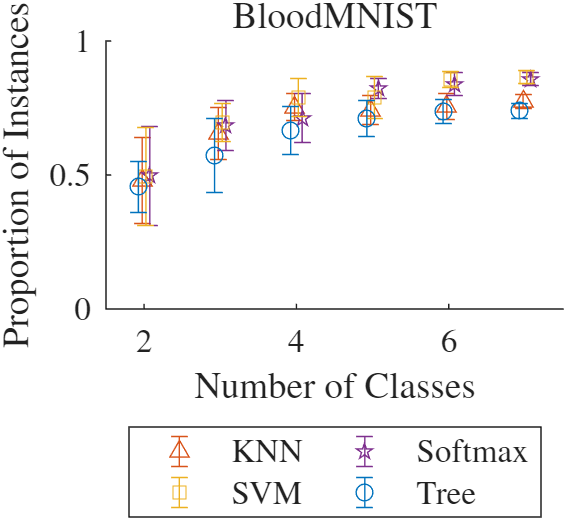}
         \caption{}
     \end{subfigure}
     \begin{subfigure}[b]{0.15\textwidth}
         \centering
         \includegraphics[width=\textwidth]{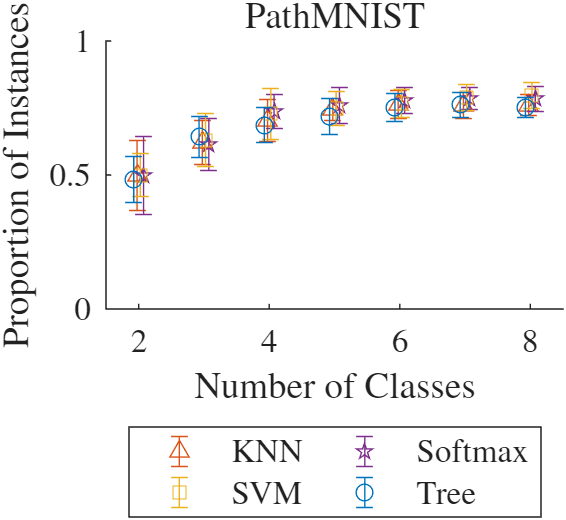}
         \caption{}
     \end{subfigure}
     \begin{subfigure}[b]{0.15\textwidth}
         \centering
         \includegraphics[width=\textwidth]{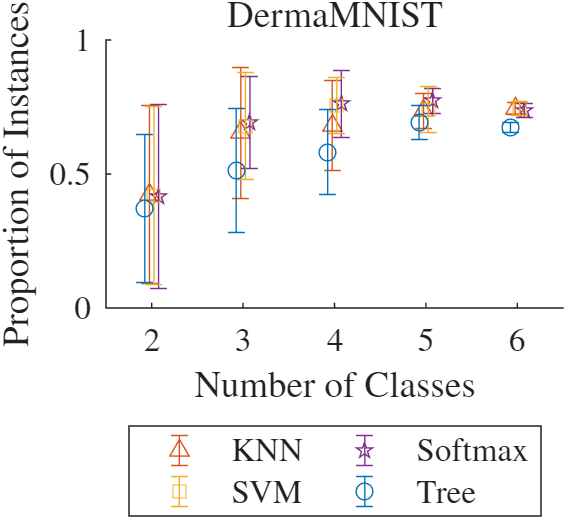}
         \caption{}
     \end{subfigure}
     \begin{subfigure}[b]{0.15\textwidth}
         \centering
         \includegraphics[width=\textwidth]{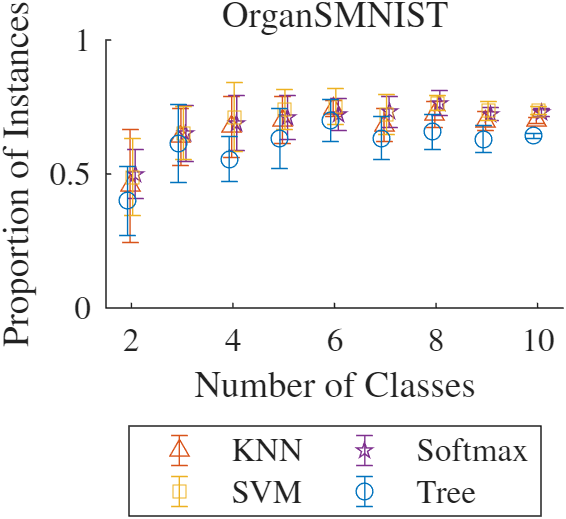}
         \caption{}
     \end{subfigure}
         \end{minipage}
}
    \caption{Proportion of TN elements (open points) and TP elements (filled points) within all instances in the confusion matrix for increasing number of classes. . Points are median values and errorbars are median absolute deviation from the class-wise scores over 10 class subsampling runs.}
    \label{fig:ProportionAlpha} 
\end{figure}
\end{landscape}

\begin{landscape}
\begin{figure}[!]
     \centering
     \resizebox{\linewidth}{!}{%
    \begin{minipage}{\linewidth}
    \centering
     \begin{subfigure}[b]{0.15\textwidth}
         \centering
         \includegraphics[width=\textwidth]{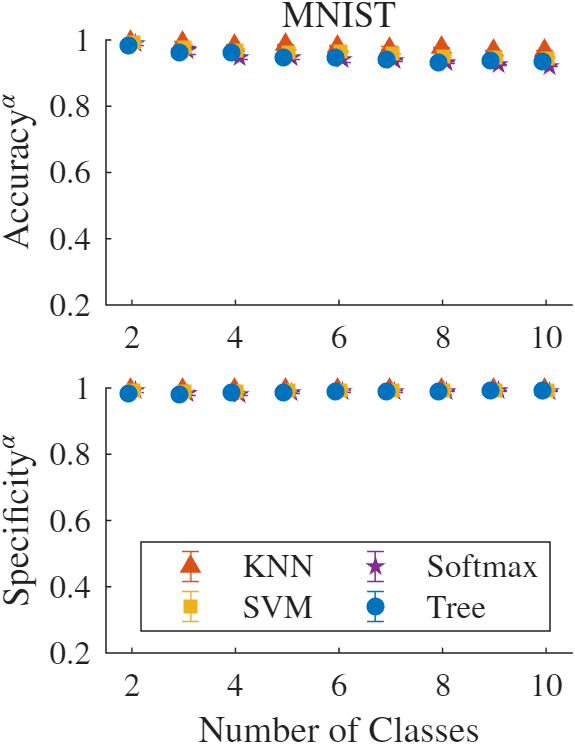}
         \caption{}
     \end{subfigure}
     \begin{subfigure}[b]{0.15\textwidth}
         \centering
         \includegraphics[width=\textwidth]{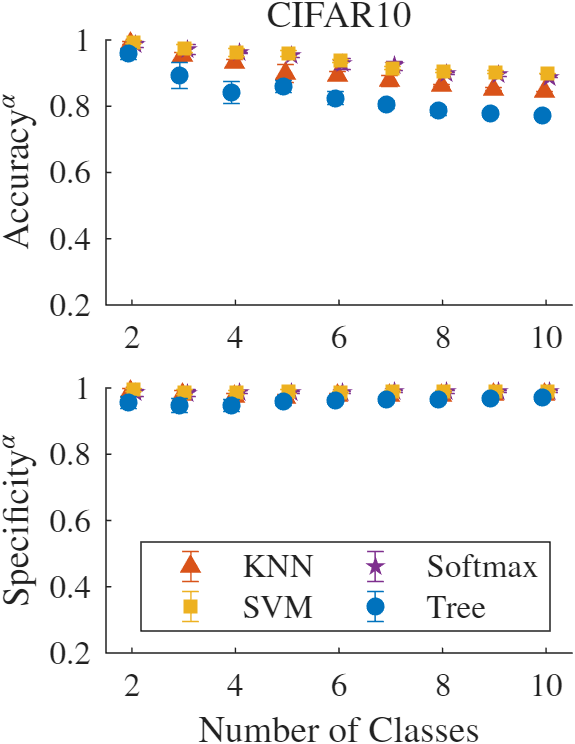}
         \caption{}
     \end{subfigure}
     \begin{subfigure}[b]{0.15\textwidth}
         \centering
         \includegraphics[width=\textwidth]{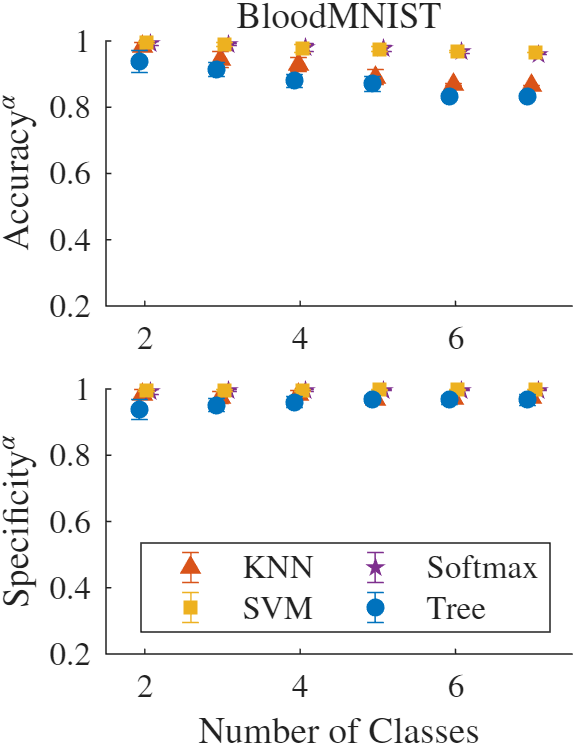}
         \caption{}
     \end{subfigure}
     \begin{subfigure}[b]{0.15\textwidth}
         \centering
         \includegraphics[width=\textwidth]{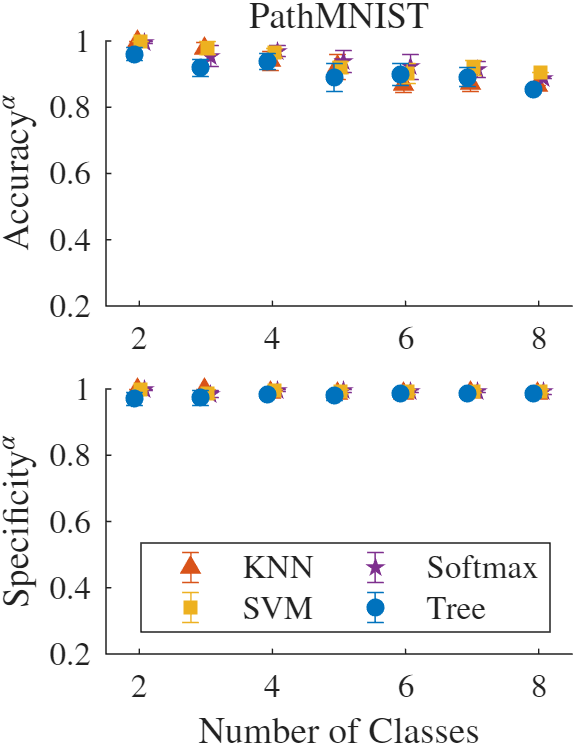}
         \caption{}
     \end{subfigure}
     \begin{subfigure}[b]{0.15\textwidth}
         \centering
         \includegraphics[width=\textwidth]{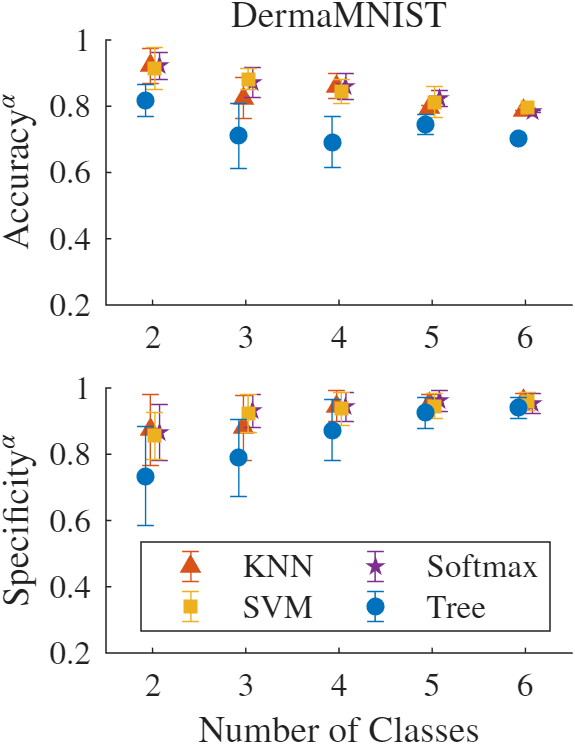}
         \caption{}
     \end{subfigure}
     \begin{subfigure}[b]{0.15\textwidth}
         \centering
         \includegraphics[width=\textwidth]{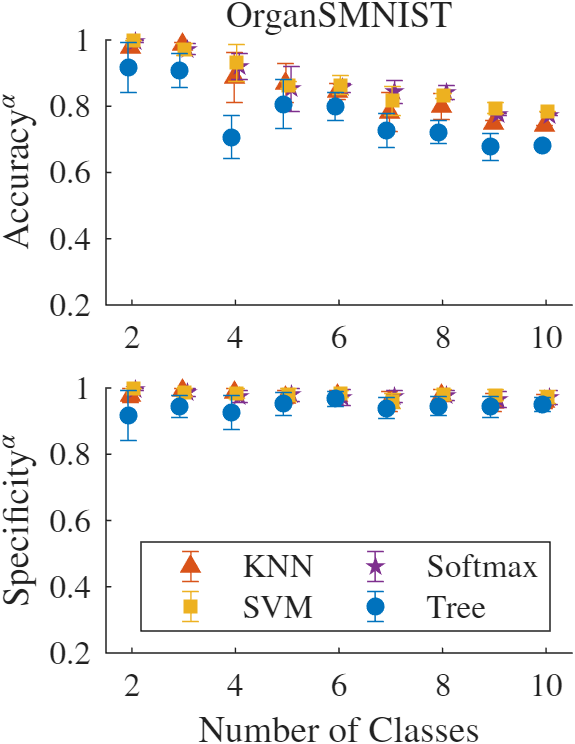}
         \caption{}
     \end{subfigure}
      \end{minipage}
}
    \caption{Accuracy and Sensitivity metrics calculated with TN$^\alpha$ in place of the traditional definition.}
    \label{fig:metric_TNalpha} 
\end{figure}

\begin{figure}[!]
     \centering
     \resizebox{\linewidth}{!}{%
    \begin{minipage}{\linewidth}
    \centering
     \begin{subfigure}[b]{0.15\textwidth}
         \centering
         \includegraphics[width=\textwidth]{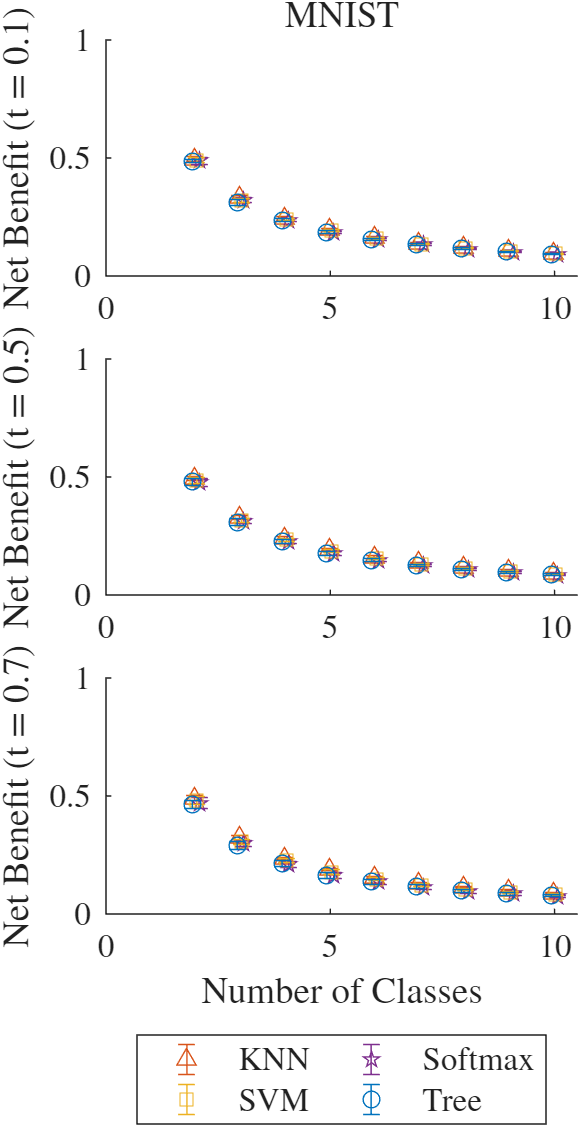}
         \caption{}
     \end{subfigure}
     \begin{subfigure}[b]{0.15\textwidth}
         \centering
         \includegraphics[width=\textwidth]{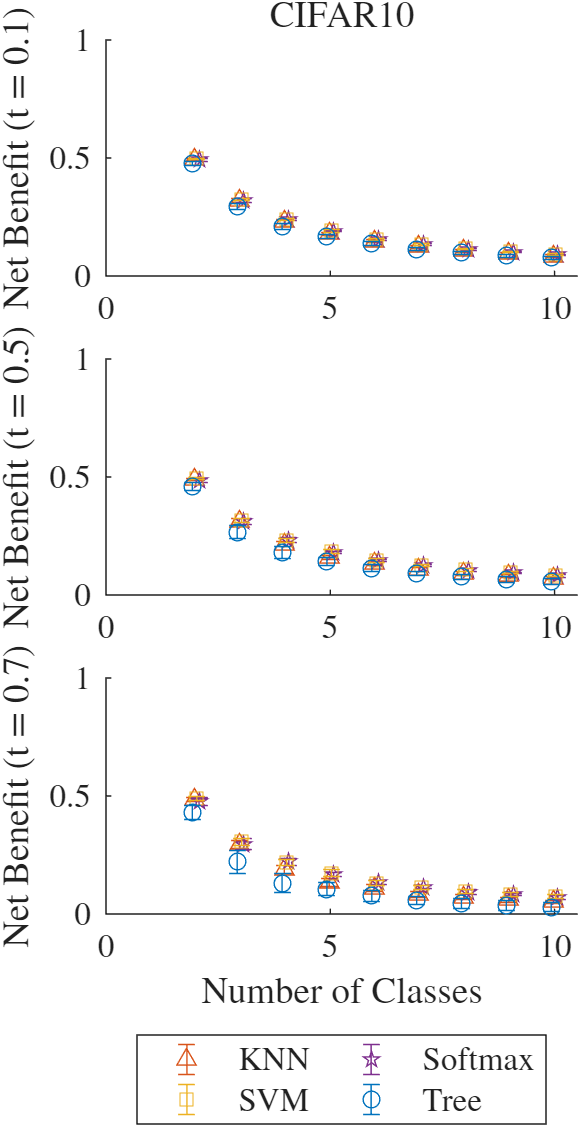}
         \caption{}
     \end{subfigure}
     \begin{subfigure}[b]{0.15\textwidth}
         \centering
         \includegraphics[width=\textwidth]{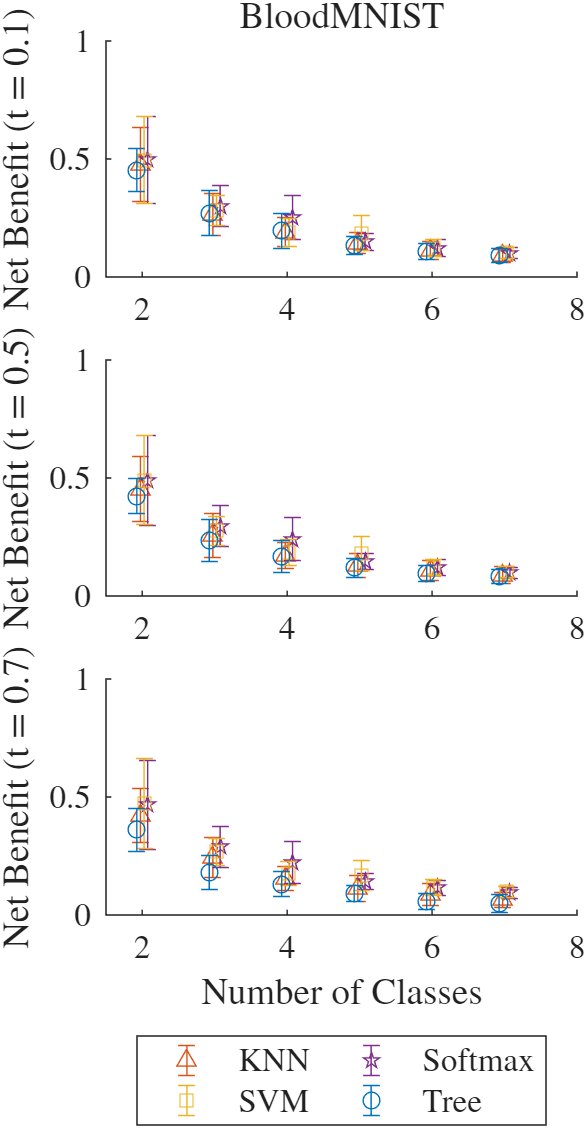}
         \caption{}
     \end{subfigure}
     \begin{subfigure}[b]{0.15\textwidth}
         \centering
         \includegraphics[width=\textwidth]{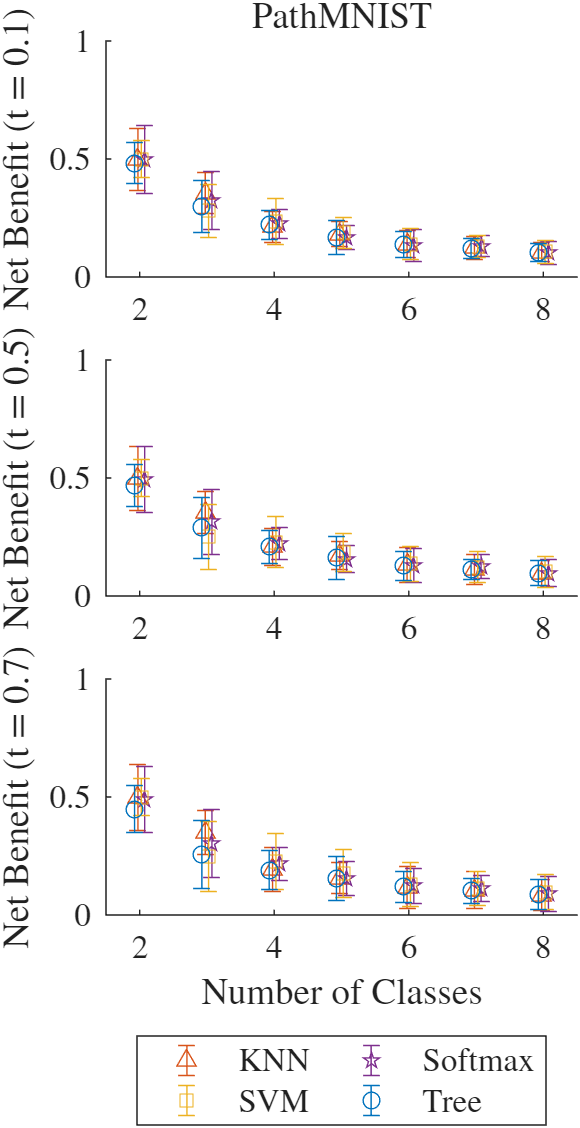}
         \caption{}
     \end{subfigure}
     \begin{subfigure}[b]{0.15\textwidth}
         \centering
         \includegraphics[width=\textwidth]{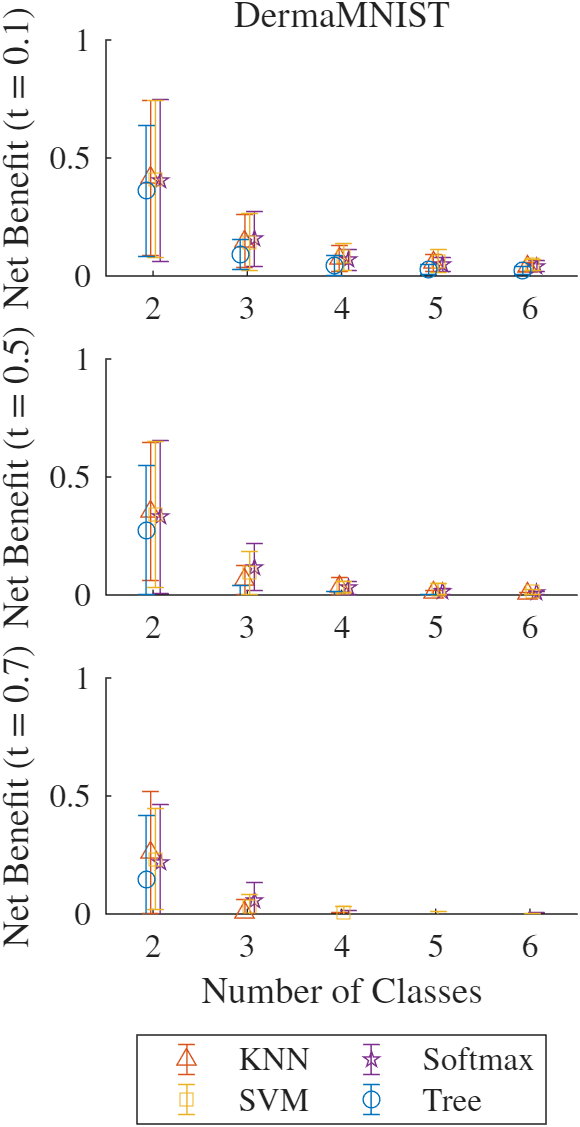}
         \caption{}
     \end{subfigure}
     \begin{subfigure}[b]{0.15\textwidth}
         \centering
         \includegraphics[width=\textwidth]{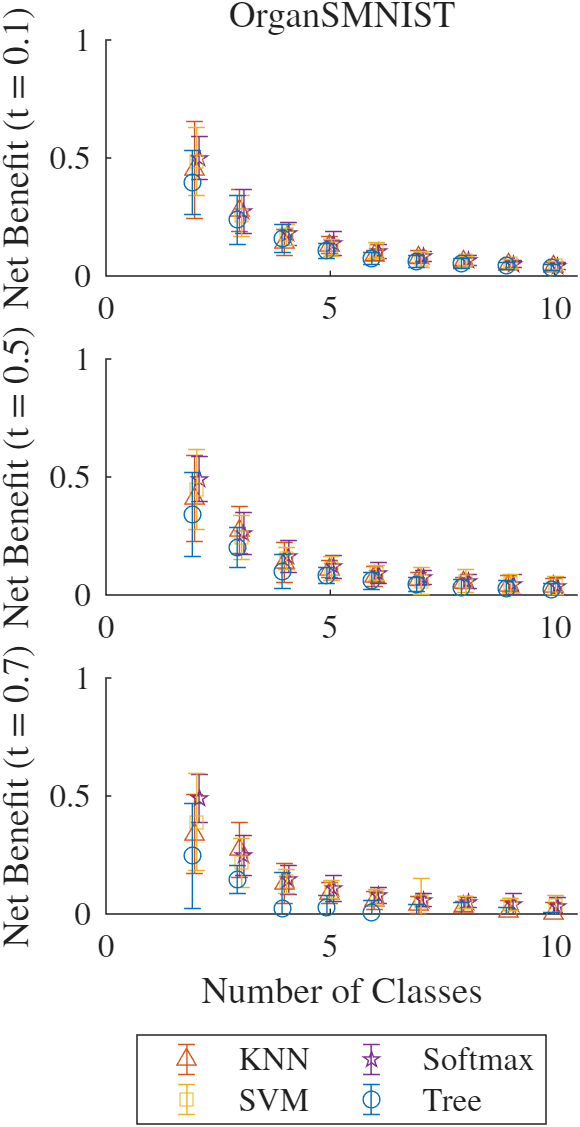}
         \caption{}
     \end{subfigure}
      \end{minipage}
}
    \caption{Net Benefit dependence on number of classes for low ($t=$0.1, top row), balanced ($t=$0.5, middle row) and high ($t=$0.7, bottom row) thresholds. Columns are different datasets containing the four models. Points are median values and errorbars are median absolute deviation from the class-wise scores over 10 class subsampling runs}
    \label{fig:Netbenefit} 
\end{figure}

\end{landscape}

\bibliographystyle{IEEEtran}
\bibliography{KBS/sample}

\end{document}